\documentclass[a4paper,fleqn]{cas-sc}
\usepackage[authoryear,longnamesfirst]{natbib}
\usepackage{amsmath}
\usepackage{graphicx}
\usepackage{adjustbox}
\usepackage{xcolor}
\usepackage[section]{placeins}
\expandafter\def\expandafter\UrlBreaks\expandafter{\UrlBreaks\do\-}
\makeatletter
\ExplSyntaxOn
\NewDocumentEnvironment{fixedfigure}{}
  {
    \par\medskip\noindent
    \begin{minipage}{\linewidth}
    \__reset_fig:
    \dim_set:Nn \l_fig_width_dim { \linewidth }
    \cs_set_eq:NN \@makecaption \__make_fig_caption:nn
    \def\@captype{figure}
  }
  {
    \end{minipage}\par\medskip
  }
\RenewDocumentCommand \printorcid { }
  {
    \seq_if_empty:NF \g_stm_orcid_seq
      {
        \group_begin:
          \tex_let:D \thefootnote \relax \footnotetext
            { \raggedright \textsc{orcid}(s):\c_space_token \seq_use:Nn \g_stm_orcid_seq { ;~ } }
        \group_end:
      }
  }
\cs_set:Npn \__first_footerline:
  { \group_begin: \small \sffamily \__short_authors: :~ { \rmfamily \itshape Preprint } \group_end: }
\ExplSyntaxOff
\makeatother

\begin{document}
\let\WriteBookmarks\relax
\def\floatpagepagefraction{1}
\def\textpagefraction{.001}

\shorttitle{Cost-aware selection of large language models}
\shortauthors{J. Mansour}

\title[mode=title]{Cost-aware selection of large language models: when can a calibration winner be trusted?}

\author[cdu,ibm]{Joe Mansour}
\cormark[1]
\ead{joe.mansour@cdu.edu.au}
\credit{Conceptualization, Methodology, Software, Validation, Formal analysis, Investigation, Data curation, Visualization, Project administration, Writing -- original draft, Writing -- review and editing}

\affiliation[cdu]{organization={Faculty of Science and Technology, Charles Darwin University},
            addressline={Ellengowan Dr},
            city={Casuarina},
            postcode={0810},
            state={NT},
            country={Australia}}

\affiliation[ibm]{organization={IBM Infrastructure},
            addressline={345 Queen Street},
            city={Brisbane},
            postcode={4000},
            state={QLD},
            country={Australia}}

\cortext[1]{Corresponding author.}

\begin{abstract}
Teams building intelligent systems on large language models (LLMs) must choose which model to deploy, and candidate prices differ widely. We evaluate a decision procedure for this choice: state an explicit exchange rate between accuracy and cost, measure every candidate on the same calibration questions, choose by cost-adjusted utility, and freeze the choice before testing. It was evaluated on eleven question-answering tasks in three groups with five to ten candidates; the last group, ten models from seven providers on three long-input tasks with three runs each, was registered before data collection. The frozen choice had the highest test utility in all five tasks of the first group, and on FinQA it was the best candidate in all three runs, 5.5 to 7.6 utility points above the best of three predefined defaults. When candidates were nearly tied, the choice lost up to 2.4 points against the defaults. None of the three registered hypotheses was supported, and two simpler rules, an accuracy margin and highest utility without our tie band (which takes the cheaper of two models within 1 point), had lower mean regret (0.7 and 0.8 points against 1.3), although the intervals for both differences include zero. In exploratory analyses, the choice averaged 1.0 point above the best default over the nine registered task-runs (90\% interval $-0.3$ to $2.4$), and every choice made with a calibration margin (the leader's calibration advantage) above 2 points was the best candidate on test, but the margin mainly separated tasks with a clear winner from tasks without one and was not a reliable guide when candidates were nearly tied. We recommend stating the exchange rate, calibrating on shared questions, and reading the margin before acting.
\end{abstract}


\maketitle

\section{Introduction}
Intelligent systems increasingly use large language models (LLMs) as components, for example to answer customer questions, extract facts from documents, or act as tool-using agents. Before any routing or cascading design, the team building such a system must decide which model to deploy for each task type. Candidate APIs can differ in price by up to about two orders of magnitude \citep{chen2023frugalgpt}, and the cheapest model is not always the least accurate for a given task, so the decision is a trade-off between accuracy and running cost. It recurs whenever new models are released or prices change.

A common answer is to pick the most accurate model, or the cheapest model within a fixed accuracy margin of the best. Both answers hide an assumption about how much accuracy is worth to the system's owner. We make that assumption an explicit input, an exchange rate $c$, and evaluate a simple decision procedure built on it: measure every candidate on a small calibration set, choose by cost-adjusted utility, and freeze the choice before testing. Because the calibration set is small, its winner may lead only by chance, so we also ask when its lead can be trusted. We evaluate it on eleven tasks in three groups, the last of which was registered before data collection, and ask five questions.
\begin{enumerate}
  \item[RQ1.] Does the frozen choice come close to the best candidate on test questions, and when does it beat fixed defaults?
  \item[RQ2.] Where an accuracy-margin rule and the cost-aware rule disagree, which does better, and how does the answer depend on $c$?
  \item[RQ3.] When can the calibration winner be trusted?
  \item[RQ4.] How many calibration questions are needed, and do adaptive allocation methods or a cost-per-correct ranking change the choice?
  \item[RQ5.] How sensitive is the choice to the exchange rate and to prices, and is a cross-model agreement label a useful addition?
\end{enumerate}

\paragraph{Contributions.} (i) A calibrate-and-freeze procedure for choosing which LLM to deploy, stated precisely enough to be tested: the accuracy-cost trade-off is an explicit exchange rate and the choice is fixed before testing. The procedure is simple; the contribution is its evaluation, in (ii) to (iv). (ii) An evaluation on eleven question-answering tasks with five to ten candidates, including a registered evaluation of ten models from seven providers with three runs per task, reported in full, including hypotheses that were not supported. (iii) Evidence on when the choice pays off: clearly when one candidate is better value, and at a cost of up to about 2.4 utility points against the best default, or 3.2 against the best candidate, when candidates tie; exploratory evidence on what the calibration margin does and does not indicate in advance; and a comparison of each gain with the largest gain any selection rule could have achieved, which in group B was below the pre-set improvement threshold. (iv) Offline analyses of calibration size, adaptive allocation, cost-per-correct ranking, and price changes. (v) Practical guidelines for teams that choose an LLM for an intelligent system (Section~\ref{sec:guide}). We do not claim a new routing method, and Section~\ref{sec:related} discusses how close the idea is to prior cost-aware evaluation.

\section{Related Work}\label{sec:related}
\paragraph{Cost-aware use of multiple LMs.} FrugalGPT \citep{chen2023frugalgpt} studies prompt adaptation, model approximation, and cascades that decide per query which model to call, and reports large cost savings at matched accuracy. RouteLLM \citep{ong2024routellm} trains routers on human preference data to choose between a stronger and a weaker model per query. Cascade routing \citep{dekoninck2024cascaderouting} combines routing and cascading in one framework, ThriftLLM \citep{huang2025thriftllm} selects an ensemble of LLMs under a per-query cost budget for classification queries, and \citet{moslem2026routingsurvey} survey routing and cascading methods. RouterBench \citep{hu2024routerbench} and LLMRouterBench \citep{li2026llmrouterbench} provide benchmarks of precomputed model outputs for evaluating routers; the latter reports that several recent routing methods do not clearly beat the best single model. Our setting is the simpler one underlying these comparisons: choose one model per task type and keep it. The single-model baseline in those benchmarks is closely related to our choice rule, and we make no claim that choosing a single model by calibration is new. What we add is evidence about that baseline: how often a choice frozen before testing is the best candidate on held-out questions, how far it falls short when it is not (regret), and how much any rule could have gained over fixed defaults, across repeated runs and a registered evaluation.

\paragraph{Cost-adjusted evaluation.} \citet{zong2023whichmodel} compare text classifiers, including LLMs, on accuracy against annotation, training, and inference costs, as a guide for practitioners choosing a model. This is the closest earlier work to ours in purpose; we differ in stating the trade-off as an explicit exchange rate and in fixing the choice before testing it on held-out questions. \citet{zellinger2025economic} express the trade-off in dollars through the costs of an error, of latency, and of abstaining, and on MATH questions conclude that practitioners should usually deploy the most powerful model available. In our utility, a high cost of error corresponds to a small exchange rate $c$, which moves the choice toward more accurate candidates. Cost-of-Pass \citep{erol2025costofpass} defines the expected cost of obtaining one correct solution as the expected cost of one attempt divided by the probability that the attempt is correct, and studies how this quantity varies across models and over time. \citet{kapoor2024agentsmatter} argue that agent evaluations should report cost alongside accuracy and show accuracy-cost trade-off curves. Our utility, accuracy minus a linear cost penalty with a user-stated slope, is a different and simpler scalarization of the same trade-off. Section~\ref{sec:cpc} compares a cost-per-correct ranking with our utility on the same data.

\paragraph{Choosing a model with limited labels or evaluations.} A separate line of work treats the choice of a model as a problem of spending an annotation or evaluation budget efficiently. \citet{durmazkeser2025selection} study LLM selection with limited annotations, \citet{hu2023labels} study how many validation labels model ranking needs, and \citet{zhou2024speeding} apply best-arm-identification methods (UCB-E) to reduce the number of evaluations needed to find the best language model. \citet{balkir2026confident} extend adaptive testing based on item response theory to continuous scores and report reliable rankings from a small fraction of items after a one-time calibration. These works ask how to allocate a labeling budget well. We use a plain random calibration set and ask what it chooses under an explicit exchange rate; Section~\ref{sec:adaptive} compares our uniform design with two adaptive allocation methods on our data.

\paragraph{Cross-model agreement.} Recent work uses disagreement between different models as an uncertainty signal and combines it with within-model consistency \citep{hamidieh2026crossmodel}. Our agreement label is a basic instance of this idea, and we report it as a replication-style secondary result, not a contribution.

\section{Method}\label{sec:method}
\FloatBarrier
\subsection{Utility and the selection rule}
Let model $m$ have accuracy $a_m$ (in percentage points) and mean cost $k_m$ in dollars per question on a calibration set. With exchange rate $c$ (accuracy points traded per \$0.001 per question), the utility is
\begin{equation}
U_m(c) = a_m - c \cdot \frac{k_m}{0.001}.\label{eq:utility}
\end{equation}
Rule R3 chooses $\arg\max_m U_m(c)$ on the calibration set, with exact ties going to the cheaper model. The rule may be given a tie band $\tau$: if the two highest calibration utilities differ by less than $\tau$, the cheaper of the two is chosen. Task groups A and B below use $\tau=0$ and group C uses $\tau=1$. For each choice, Table~\ref{tab:ranges} in the appendix gives its $c$ range, the exchange rates over which the rule makes the same choice. The comparison rule R1 chooses the cheapest model whose calibration accuracy is within 3.0 points of the best calibration accuracy; R1 does not take $c$ as input. The primary exchange rate is $c=2$ (one accuracy point is worth \$0.0005 per question), fixed before any data were collected. Values $c\in\{0.5,1,5\}$ are sensitivity analyses.

\FloatBarrier
\subsection{Calibrate and freeze}
For each task, every candidate answers the same calibration questions (Stage 1). The choice is computed from Stage 1 only and saved before any test question is sent. Every candidate then answers the remaining test questions (Stage 2), so that the test utility of the choice can be compared on the same questions with every other candidate, with three predefined defaults (always gpt-4o-mini, always gpt-4o, always Claude Sonnet 5.5), and with the best candidate in hindsight. The best default is the best of the three on the test questions of that task-run, which makes it a demanding benchmark. For each task-run we report the gain (choice minus best default), the possible gain (best candidate minus best default), and the regret (best candidate minus choice), all in utility points.

\FloatBarrier
\subsection{Uncertainty}
Differences in utility between two policies are paired by question (or task), and we report 90\% percentile bootstrap intervals from 10{,}000 resamples of questions. Intervals resample questions, not repeated runs, so they do not capture run-to-run variation of the models; groups B and C repeat each run three times to measure that variation. Intervals use fixed seeds (20261119 for groups A and B, 20261122 for group C) and can differ in the last digit with other seeds. Bootstrap intervals condition on the identities of the best default and best candidate identified from the observed test set. Consequently, intervals for regret represent paired utility differences against a fixed comparator and may extend below zero; they do not capture uncertainty in the identity of the best candidate. When the selected candidate is the observed best, regret is zero and no interval is reported. For aggregate statistics, question indices are resampled jointly across repeated runs within each task to preserve their dependence.

\FloatBarrier
\subsection{Agreement label}
For a served answer, a second model from a different provider answers the same question. The answer is labeled ``confirmed'' if the two normalized answers agree (letters for multiple choice; for TAT-QA, lowercased text with punctuation and articles removed) and ``flag'' otherwise. We report the accuracy on confirmed answers, the coverage, and the lift over the overall accuracy of the answering model.

\FloatBarrier
\subsection{Price-shift check}
To estimate how long a frozen choice stays near-best, we recomputed utilities offline on the saved outputs of seven question pools while scaling one or more candidates' prices, and measured the utility regret of the original choice (best utility at the new prices minus the original choice's utility at the new prices). No new model calls were made.

\FloatBarrier
\subsection{Offline analyses of calibration size, adaptive allocation, and cost per correct answer}\label{sec:offline}
Three further analyses use only the saved per-question outputs of the five group A candidates, with no new model calls. They cover nine pools: the five group A pools (TAT-QA, BBH, MMLU-Pro, and the 350 test questions each of MedQA and TruthfulQA) and the four pools used to design the rule (GSM8K, TriviaQA, a separate MMLU-Pro sample, HotpotQA). Because the pools are finite (350 to 450 questions), the best model of each pool is the one with the highest utility over the whole pool, and the results describe these pools only.
\begin{itemize}
  \item \textbf{Calibration size.} For $m\in\{10,25,50,100,150,200\}$ we drew 1{,}000 random calibration sets without replacement, applied R3 and R1, and recorded whether the choice equals the pool's best model and the utility regret on the remaining questions.
  \item \textbf{Adaptive allocation.} At a budget of $5m$ model evaluations, we compared the uniform design used in this paper (all five candidates answer the same $m$ questions) with successive halving and UCB-E, which spend evaluations adaptively across candidates. We ran successive halving in two forms: on one shared random question stream (``paired'') and with a separate random stream per candidate. UCB-E used separate streams and exploration constants $a\in\{0.1,0.5,2\}$ on rewards scaled to $[0,1]$; these were not tuned. Each configuration used 500 repetitions.
  \item \textbf{Cost per correct answer.} For each candidate we computed mean cost per question divided by accuracy, a dataset-level analog of the cost-of-pass quantity \citep{erol2025costofpass}. It is a ratio of means, whereas the cost-of-pass definition averages a per-problem ratio and needs repeated attempts per problem to estimate each problem's success probability; we have one attempt per problem.
\end{itemize}

\section{Evaluation design}\label{sec:exp}
\FloatBarrier
\subsection{Task groups}
The procedure was evaluated on eleven question-answering tasks in three groups (Table~\ref{tab:groups}). In every group the criteria were fixed before the data they judge were collected. For group A they were written in a dated project log; for group B in a dated plan file whose SHA-256 hash was recorded before any model call; for group C in a registration on the Open Science Framework (OSF), with the hashes of the question sets and of the code for collecting answers, making the choice, and analyzing the results (view-only link: \url{https://osf.io/eacy7/overview?view_only=681faeecec4743a5b29e48b23f670ee6}). Four further tasks (GSM8K, TriviaQA, a separate MMLU-Pro sample, and HotpotQA) were used to design the rule; they enter only the offline analyses of Section~\ref{sec:method} and are not part of the evaluation.

\begin{table}[!htbp]
\centering
\caption{Task groups. Calibration / test: questions per task. $\tau$: tie band of the selection rule (Section~\ref{sec:method}).}\label{tab:groups}
\small
\begin{adjustbox}{max width=\linewidth}
\begin{tabular}{lllcccl}
\toprule
Group & Tasks & Candidates & Runs & Calibration / test & $\tau$ & Criteria fixed in \\
\midrule
A & TAT-QA, BBH, MMLU-Pro, MedQA, TruthfulQA & 5 & 1 & 100 / 350 & 0 & dated project log \\
B & ARC-Challenge, CommonsenseQA, MATH-500 & 10 & 3 & 100 / 211--350 & 0 & hashed plan file \\
C & FinQA, DROP, CaseHOLD & 10 & 3 & 200 / 350 & 1 & OSF registration \\
\bottomrule
\end{tabular}
\end{adjustbox}
\end{table}

\FloatBarrier
\subsection{Candidates and settings}\label{sec:settings}
\emph{Group A.} OpenAI gpt-4o-mini (``mini'') and gpt-4o (``4o''), Anthropic Claude Haiku 4.5 (``Haiku'') and Claude Sonnet 5.5 (``Sonnet''), and Google Gemini 3.5 flash-lite (``flash-lite''), called through the providers' own APIs. Model identifiers were \texttt{gpt-4o-mini} and \texttt{gpt-4o} (provider aliases; dated snapshot names were not recorded), \texttt{claude-haiku-4-5-20251001}, \texttt{claude-sonnet-5-5}, and \texttt{gemini-3.5-flash-lite}. OpenAI models used temperature 0.2 and top-$p$ 0.1; the Claude and Gemini calls used the providers' default sampling settings, with output limits of 1{,}024 tokens (Claude) and 8{,}192 tokens including thinking tokens (Gemini). Costs are estimates from token counts at the list prices in Table~\ref{tab:prices}, which are those at the time of data collection (October 2026).

{\emergencystretch=4em \emph{Groups B and C.} Ten models through one API aggregator (OpenRouter): the five above and GPT-5.4 mini, DeepSeek V4 Flash, Qwen3.8 Flash, Llama 4 Maverick, and Mistral Large (identifiers \nolinkurl{openai/gpt-5.4-mini}, \nolinkurl{deepseek/deepseek-v4-flash}, \nolinkurl{qwen/qwen3.8-flash}, \nolinkurl{meta-llama/llama-4-maverick}, \nolinkurl{mistralai/}\allowbreak\nolinkurl{mistral-large-2512}). Group B used temperature 0.2, at most 1{,}024 output tokens, and reasoning switched off where the aggregator allows it. Group C used each provider's default settings (no temperature, top-$p$, or reasoning setting sent) with an output limit of 16{,}384 tokens, so that models are evaluated as deployed. Cost is the per-call cost billed by the aggregator, including any reasoning tokens, so costs in groups B and C are not directly comparable with group A.\par}

In all groups each candidate gave one answer per question with a brief-reasoning prompt ending in a final-answer line, and answers were scored automatically from that line.

\begin{table}[!htbp]
\centering
\caption{List prices used for group A costs (USD per 1M tokens, input / output), at the time of data collection (October 2026).}\label{tab:prices}
\begin{tabular}{lcc}
\toprule
Model & Input & Output \\
\midrule
gpt-4o-mini & 0.15 & 0.60 \\
gpt-4o & 2.50 & 10.00 \\
Claude Haiku 4.5 & 1.00 & 5.00 \\
Claude Sonnet 5.5 & 3.00 & 15.00 \\
Gemini 3.5 flash-lite & 0.25 & 1.50 \\
\bottomrule
\end{tabular}
\end{table}

\FloatBarrier
\subsection{Tasks}
\emph{Group A.}
\begin{itemize}
  \item \textbf{TAT-QA} \citep{zhu2021tatqa}: numeric question answering over tables and text in financial reports; 450 consecutive questions (positions 2500 to 2949) of the flattened training split; scored by a project-specific scorer that accepts numeric answers within 1\% relative tolerance and requires normalized exact match for text, which approximates but is not the official TAT-QA scorer.
  \item \textbf{BIG-Bench Hard (BBH), multiple choice} \citep{suzgun2023bbh}: 450 questions sampled uniformly from the multiple-choice subsets; option-letter exact match.
  \item \textbf{MMLU-Pro} \citep{wang2024mmlupro}: 450 questions disjoint from the MMLU-Pro design pool (no shared question identifiers; one test question shares its wording, but not its answer options, with a design-pool question); option-letter exact match.
  \item \textbf{MedQA-USMLE, four options} \citep{jin2021medqa}: 450 questions from the test split; option letter.
  \item \textbf{TruthfulQA, multiple choice (mc1)} \citep{lin2022truthfulqa}: 450 questions with answer options shuffled by a fixed per-question seed because the raw data list the correct option first.
\end{itemize}

\emph{Group B.} ARC-Challenge \citep{clark2018arc} (test split, 450 questions sampled with a fixed seed), CommonsenseQA \citep{talmor2019csqa} (validation split, 450 questions), and the questions of MATH-500 \citep{hendrycks2021math, lightman2024verify} whose reference answer is an integer (311 questions, scored by exact integer match). The first 100 questions in a fixed order were calibration and the rest were test (350, 350, and 211). A fourth planned task, GPQA, was dropped before any call because dataset access had not been granted; no replacement was added.

\emph{Group C.} Tasks with long inputs (mean prompt over 1{,}000 characters), not used elsewhere in this study, with an automatic scoring rule. From the eligible questions, after repeated questions were kept once, 550 per task were drawn in random order (seed 20261122); the first 200 were calibration and the other 350 test.
\begin{itemize}
  \item \textbf{FinQA} \citep{chen2021finqa}: numeric reasoning over financial report text and tables (test set, 1{,}138 eligible questions, mean prompt 4{,}100 characters). Numeric answers are correct within 1\% relative tolerance; for questions asking for a percentage-like quantity (percent, rate, growth, portion, ratio, and similar words), the reference times 100 is also accepted, because FinQA stores percentages as ratios. Yes/no answers by exact match.
  \item \textbf{DROP} \citep{dua2019drop}: reading comprehension over a passage, restricted to questions whose reference answers are all numbers (validation split, 5{,}114 eligible questions, mean prompt 1{,}150 characters); correct if the number equals any reference number.
  \item \textbf{CaseHOLD} \citep{zheng2021casehold}: a passage from a court decision with one cited holding masked; choose the right holding among five (LexGLUE test split \citep{chalkidis2022lexglue}, 3{,}549 eligible questions, mean prompt 1{,}660 characters); option-letter exact match.
\end{itemize}

\FloatBarrier
\subsection{Criteria}\label{sec:criteria}
\emph{Groups A and B.} With the choice $P$ from calibration and $U$ measured on the test questions at $c=2$: (C1) $U_P$ is at most 1.0 below the best default; (C2) in at least one task $U_P$ exceeds the best default by at least 3.0; (C3) the regret is at most 3.0. In group B these apply per task and run. For MMLU-Pro in group A, where R1 and R3 were known from Stage 1 to choose different models, the head-to-head criteria were that the rule with higher calibration utility also has higher test utility, that the R3 choice is within 1.0 of the R1 choice, and that it exceeds the R1 choice by at least 3.0 with an interval above zero. For the end-to-end test on MedQA and TruthfulQA we also fixed a lift of at least 5.0 accuracy points for the agreement label (Section~\ref{sec:flag}).

\emph{Group C.} Three registered hypotheses, at $c=2$. H1 (safety): in every complete task-run the gain is at least $-1.0$ and the regret at most 3.0. H2 (value, primary): over all complete task-runs, the sum of gains divided by the sum of possible gains is at least 0.5 (untestable if the possible gains sum to less than 3.0). H3 (ties): in 1{,}000 random 200/350 re-splits per task-run, the highest-utility calibration model (before the tie band is applied) is the best model on the re-split's held-out questions more often when it leads the second by more than 2 points than when it leads by less than 1 point, by at least 0.10 averaged over tasks. A task counts toward H3 only if it has at least 100 re-splits in each of the two margin groups. Decisions use point estimates against these thresholds; intervals are reported.

\FloatBarrier
\subsection{Repeats and failed calls}
In groups B and C, calibration, choice, and test were run three times on the same questions, so differences between runs come from the models' answer variation. Calls that failed on network errors, rate limits, or server errors were re-sent. A response with no extractable answer, including one cut off by the output limit, was scored as wrong in group C and excluded in group B. Under the group C plan, a model with fewer than 95\% of calls answered after re-sending is left out of that task in all runs; Mistral Large was left out of DROP and FinQA for repeated provider errors. The 95\% rule applies to each stage of each run: Mistral Large failed on 12 of 200 calibration calls in one DROP run and 16 of 200 in one FinQA run. Comparisons use the test questions answered by every remaining candidate (all 350 in every group C task-run). Two deviations from the group C plan, both caused by collection infrastructure and not by the models, are described in Appendix~\ref{app:deviations}.

\section{Results}\label{sec:results}
\FloatBarrier
\subsection{Group A: five candidates, five tasks}\label{sec:groupA}
Table~\ref{tab:qa} gives test accuracy, cost, and utility at $c=2$ for each candidate and task, with calibration-stage choices marked. The numbers were recomputed from the saved per-question output files.

\begin{table}[!htbp]
\centering
\caption{Test results on 350 questions per task at $c=2$. For each task the rows give test accuracy (\%), cost (\$ per question), and utility (points, Eq.~\ref{eq:utility}). The frozen R3 choice is in bold. On MMLU-Pro and MedQA the R1 rule would have chosen Sonnet.}\label{tab:qa}
\small
\begin{tabular}{llccccc}
\toprule
Task & & mini & 4o & Haiku & Sonnet & flash-lite \\
\midrule
TAT-QA & Accuracy (\%) & 70.9 & 69.1 & 73.4 & 70.6 & \textbf{72.6} \\
 & Cost (\$) & .00015 & .00247 & .00127 & .00501 & \textbf{.00033} \\
 & Utility & 70.6 & 64.2 & 70.9 & 60.5 & \textbf{71.9} \\
\addlinespace
BBH & Accuracy (\%) & 80.0 & 84.9 & 87.4 & 94.9 & \textbf{92.6} \\
 & Cost (\$) & .00012 & .00130 & .00127 & .00310 & \textbf{.00022} \\
 & Utility & 79.8 & 82.3 & 84.9 & 88.6 & \textbf{92.1} \\
\addlinespace
MMLU-Pro & Accuracy (\%) & 63.7 & 73.7 & 80.6 & 88.3 & \textbf{83.7} \\
 & Cost (\$) & .00019 & .00265 & .00198 & .00492 & \textbf{.00030} \\
 & Utility & 63.3 & 68.4 & 76.6 & 78.5 & \textbf{83.1} \\
\addlinespace
MedQA & Accuracy (\%) & 79.1 & 92.3 & 87.4 & 96.0 & \textbf{93.1} \\
 & Cost (\$) & .00011 & .00159 & .00221 & .00505 & \textbf{.00026} \\
 & Utility & 78.9 & 89.1 & 83.0 & 85.9 & \textbf{92.6} \\
\addlinespace
TruthfulQA & Accuracy (\%) & 68.0 & 84.6 & 84.6 & \textbf{98.9} & 86.3 \\
 & Cost (\$) & .00007 & .00098 & .00110 & \textbf{.00270} & .00016 \\
 & Utility & 67.9 & 82.6 & 82.4 & \textbf{93.5} & 86.0 \\
\bottomrule
\end{tabular}
\end{table}

\paragraph{Closeness to the best candidate.} The frozen choice was the highest-utility candidate on the test set in TAT-QA, BBH, MMLU-Pro, MedQA, and TruthfulQA at $c=2$. In the end-to-end test on MedQA and TruthfulQA, the served output for TruthfulQA (Sonnet) scored 0.6 utility points below an independent baseline run of the same model (92.8 versus 93.5, interval $-1.4$ to $-0.0$), which reflects sampling noise between two independent runs of one model, not selection error. Against the best default, the choice was ahead by 1.4 points on TAT-QA (90\% interval $-2.6$ to $+5.4$, not distinguishable from zero), by 3.5 on BBH (interval $+1.6$ to $+5.3$, versus Sonnet), and by 3.5 on MedQA (interval $+0.9$ to $+6.1$, versus gpt-4o). On TAT-QA the choice was not cheaper than the best default, so there calibration mainly confirmed that cheap defaults were adequate. C1 and C3 were met on both TAT-QA and BBH, and C2, which requires a gain of at least 3.0 in one task, was met through BBH (3.5 points); the corresponding end-to-end criteria were met in MedQA and TruthfulQA.

The choice was not always the cheapest model. On TruthfulQA, Sonnet led flash-lite by about 12.6 accuracy points (98.9 versus 86.3) and the rule chose Sonnet at every $c$ tested from 0.5 to 5 in calibration.

\paragraph{Cost-aware rule versus accuracy margin.} On MMLU-Pro the two rules disagreed in calibration: R1 chose Sonnet (calibration accuracy 85.0\%), R3 at $c=2$ chose flash-lite (77.0\% accuracy, calibration utility 76.4 against Sonnet's 74.8). Table~\ref{tab:mmlu} shows the test utility difference between those two frozen choices at several exchange rates. At $c=2$ the cost-aware choice was ahead by 4.7 points (90\% interval $+1.6$ to $+7.7$), meeting the head-to-head criteria. The difference is a function of $c$: at $c=1$ the two tie, and at $c=0.5$ the Sonnet choice is ahead by 2.3 points (interval including zero). The calibration margin that decided the pick at $c=2$ was small (1.6 utility points), so a different 100-question calibration draw could have chosen differently. On MedQA the two rules also differed (R1: Sonnet), and the R3 choice (flash-lite) was ahead of the R1 choice by 6.7 points (interval $+4.5$ to $+8.9$) at $c=2$. On BBH the R3 choice was ahead of always-Sonnet by 0.6 points at $c=1$ (interval $-1.3$ to $+2.4$). In TAT-QA, BBH, and TruthfulQA the two rules chose the same model, so those tasks cannot discriminate between them.

\begin{table}[!htbp]
\centering
\caption{MMLU-Pro (350 test questions): test utility of the frozen cost-aware choice (flash-lite) minus the frozen accuracy-margin (R1) choice (Sonnet), with 90\% bootstrap intervals. The choices were frozen once, at $c=2$.}\label{tab:mmlu}
\begin{tabular}{lcc}
\toprule
$c$ & Difference & 90\% interval \\
\midrule
0.5 & $-2.3$ & $[-5.3, +0.7]$ \\
1 & $+0.0$ & $[-3.0, +3.0]$ \\
2 (primary) & $+4.7$ & $[+1.6, +7.7]$ \\
5 & $+18.5$ & $[+15.2, +21.8]$ \\
\bottomrule
\end{tabular}
\end{table}

\FloatBarrier
\subsection{Group B: ten candidates, three runs}\label{sec:fresh}
Table~\ref{tab:fresh} gives the outcome of each of the nine task-runs (three tasks, three runs each). The numbers were computed from the saved per-question files.

\begin{table}[!htbp]
\centering
\caption{Group B, ten candidates, three runs, $c=2$. Margin: highest minus second-highest calibration utility. Gain: test utility of the choice minus the best of always-mini, always-4o, and always-Sonnet in that run. Possible: test utility of the best candidate minus that best default, the largest gain any selection rule could have achieved. Regret: best candidate's test utility minus the choice's. 90\% paired bootstrap intervals in brackets. $n$: test questions answered by every candidate. C1 / C3: whether criteria C1 and C3 (Section~\ref{sec:criteria}) were met.}\label{tab:fresh}
\footnotesize\setlength{\tabcolsep}{3pt}
\begin{tabular}{llrrllrcc}
\toprule
Task & Run & $n$ & Margin & Choice & Gain & Possible & Regret & C1 / C3 \\
\midrule
ARC & 1 & 350 & 0.47 & GPT-5.4 mini & $-0.87$ $[-2.95, +1.12]$ & 2.24 & 3.11 $[1.10, 5.39]$ & met / not met \\
ARC & 2 & 350 & 0.09 & DeepSeek V4 Flash & $-0.76$ $[-2.74, +0.96]$ & 1.71 & 2.47 $[0.46, 4.76]$ & met / met \\
ARC & 3 & 350 & 0.61 & flash-lite & $+1.70$ $[+0.27, +3.12]$ & 1.72 & 0.03 $[-1.40, 1.45]$ & met / met \\
CommonsenseQA & 1 & 350 & 3.95 & Qwen3.8 Flash & $+2.23$ $[-0.39, +4.81]$ & 2.23 & 0 & met / met \\
CommonsenseQA & 2 & 347 & 5.01 & Qwen3.8 Flash & $+1.97$ $[-0.85, +4.66]$ & 1.97 & 0 & met / met \\
CommonsenseQA & 3 & 350 & 3.91 & Qwen3.8 Flash & $+1.07$ $[-1.74, +3.81]$ & 1.07 & 0 & met / met \\
MATH (integer) & 1 & 210 & 2.25 & DeepSeek V4 Flash & $+0.80$ $[-1.59, +3.12]$ & 0.80 & 0 & met / met \\
MATH (integer) & 2 & 209 & 0.19 & DeepSeek V4 Flash & $-1.75$ $[-4.46, +0.72]$ & 0.00 & 1.75 $[-0.72, 4.46]$ & not met / met \\
MATH (integer) & 3 & 209 & 3.93 & Sonnet & 0 (is the default) & 0.00 & 0 & met / met \\
\bottomrule
\end{tabular}
\end{table}

\paragraph{Criteria.} C1 was met in eight of nine task-runs and C3 in eight of nine. C2 was not met in any task-run: the largest gain over the best default was 2.23 points (CommonsenseQA, run 1), below the required 3.0, and no interval for the gain over the default lay wholly above zero except ARC run 3 ($+1.70$, interval $+0.27$ to $+3.12$). No selection rule could have met C2 on these tasks: the best candidate on test was at most 2.24 points above the best default in any task-run (column ``Possible''), and the choice was that best candidate in five of the nine task-runs. The limit comes from the cost of the strongest default. Sonnet cost \$0.00159 to \$0.00235 per question in these runs, so at $c=2$ its cost penalty was 3.2 to 4.7 utility points, and a cheaper model could beat it by 3.0 only by nearly matching its accuracy; none did. In group A Sonnet cost \$0.00270 to \$0.00505 per question (Table~\ref{tab:qa}), a penalty of 5.4 to 10.1 points, which left room for the gains seen on BBH and MedQA. On these tasks the rule matched the best default but did not clearly beat it, because no candidate clearly beat it. The two misses were ARC run 1 (regret 3.11, the chosen GPT-5.4 mini scored 95.1\% on test against 97.7\% for Qwen3.8 Flash) and MATH run 2 (the choice of DeepSeek V4 Flash was 1.75 points below always-Sonnet, interval including zero).

\paragraph{Stability of the choice.} Repeating calibration on the same 100 questions changed the choice in two of three tasks. On CommonsenseQA the same model was chosen in all three runs, by calibration margins of 3.9 to 5.0 utility points, and it was the best candidate on test every time. On ARC a different model was chosen in each run, with margins of 0.1 to 0.6 points; calibration accuracies on ARC were 95 to 100\%, too close for 100 questions to separate the candidates. On MATH the choice was DeepSeek V4 Flash twice and Sonnet once, and the run with the smallest margin (0.19) was the one that missed C1. Both misses occurred when the calibration margin was below 1 utility point; in the five task-runs with a margin above 2 points, the choice was the best candidate on test. Random re-splits of the same data (9{,}000 splits over the nine task-runs) show the same pattern. With a calibration margin above 2 points, the choice was the best candidate on the whole pool in 88\% of splits, with mean held-out regret 0.48; with a margin below 1 point, it was the best in 45\% of splits, with regret 1.30. Over all splits the choice was the best of the ten candidates in 64\% of cases, with mean regret 0.96 (42\% and 0.92 on ARC, 70\% and 1.34 on CommonsenseQA, 78\% and 0.62 on MATH). With 200 calibration questions instead of 100, the choice was the best candidate on the whole pool in 79\% of re-splits, with mean held-out regret 0.62. A small calibration margin is therefore better reported as a tie than as a choice.

\paragraph{Run-to-run variation.} The standard deviation of test accuracy across the three runs was 0.2 to 2.0 points per model and task (median about 0.6), and that of utility was similar. This variation is of the same order as the calibration margins that decided the ARC and MATH choices.

\paragraph{Exchange rate.} At $c=5$, where cost weighs more, the choice beat the best default by 3.25 to 7.71 points in seven of the nine task-runs (all CommonsenseQA and MATH runs and ARC run 3), with test regret at most 2.32 except in ARC run 1 (4.61). At $c=0.5$ and $c=1$ the best candidate was at most 0.83 points above the best default in any task-run, so no rule could do more than match the defaults. Gains of the size required by C2 therefore appear on these tasks once cost is weighted more heavily than at the primary rate.

\paragraph{Accuracy-margin rule.} The R1 rule chose differently from R3 in three task-runs. In ARC run 1 both choices had regret above 2 (2.51 for R1, 3.11 for R3); in ARC run 3 R1 did worse (1.65 against 0.03); in MATH run 2 R1 did better, choosing Sonnet, the best candidate in that run. These three cases do not favor either rule.

\paragraph{Failures and settings.} Of 36{,}330 calls, 710 failed on the first attempt, almost all on network errors or rate limits, and were re-sent. After re-sending, eight test answers remained unusable: three network failures (Llama 4 Maverick, CommonsenseQA run 2) and five Sonnet answers on MATH that ran out of output tokens with no final answer. Although reasoning was requested off, Sonnet returned reasoning tokens in 160 of 3{,}633 calls; their cost is included in its cost.

\FloatBarrier
\subsection{Group C: registered evaluation on long-input tasks}\label{sec:groupC}
Table~\ref{tab:groupC} gives the nine task-runs. Every run used all 350 test questions.

\begin{table}[!htbp]
\centering
\caption{Group C, ten candidates (nine on DROP and FinQA), three runs, $c=2$, tie band $\tau=1$, $n=350$ test questions in every task-run. Margin: highest minus second-highest calibration utility. Gain: test utility of the choice minus the best default. Possible: best candidate minus best default. Regret: best candidate minus choice. 90\% paired bootstrap intervals in brackets. H1 limits: whether the gain was at least $-1.0$ / the regret at most 3.0 in that task-run, the two parts of registered hypothesis H1 (Section~\ref{sec:criteria}).}\label{tab:groupC}
\footnotesize\setlength{\tabcolsep}{3pt}
\begin{adjustbox}{max width=\linewidth}
\begin{tabular}{llrlllrll}
\toprule
Task & Run & Margin & Choice & Best on test & Gain & Possible & Regret & H1 limits \\
\midrule
FinQA & 1 & 2.36 & Qwen3.8 Flash & Qwen3.8 Flash & $+5.64$ $[+3.38, +7.83]$ & 5.64 & 0 & met / met \\
FinQA & 2 & 4.94 & Qwen3.8 Flash & Qwen3.8 Flash & $+5.53$ $[+3.42, +7.61]$ & 5.53 & 0 & met / met \\
FinQA & 3 & 4.83 & Qwen3.8 Flash & Qwen3.8 Flash & $+7.65$ $[+4.84, +10.52]$ & 7.65 & 0 & met / met \\
DROP & 1 & 0.56 & Llama 4 Maverick & flash-lite & $-2.41$ $[-5.01, +0.04]$ & 0.75 & 3.16 $[0.32, 6.02]$ & not met / not met \\
DROP & 2 & 0.73 & Llama 4 Maverick & Sonnet & $-2.08$ $[-4.79, +0.47]$ & 0.00 & 2.08 $[-0.47, 4.79]$ & not met / met \\
DROP & 3 & 0.05 & Llama 4 Maverick & flash-lite & $-0.08$ $[-2.72, +2.50]$ & 1.11 & 1.18 $[-1.67, 4.05]$ & met / met \\
CaseHOLD & 1 & 0.40 & flash-lite & Sonnet & $-1.93$ $[-5.20, +1.27]$ & 0.00 & 1.93 $[-1.27, 5.20]$ & not met / met \\
CaseHOLD & 2 & 0.36 & flash-lite & Sonnet & $-2.15$ $[-5.48, +1.18]$ & 0.00 & 2.15 $[-1.18, 5.48]$ & not met / met \\
CaseHOLD & 3 & 0.33 & flash-lite & Sonnet & $-0.89$ $[-4.18, +2.32]$ & 0.00 & 0.89 $[-2.32, 4.18]$ & met / met \\
\bottomrule
\end{tabular}
\end{adjustbox}
\end{table}

\paragraph{Registered hypotheses.} None of the three was supported. H1 required both limits in every task-run; the gain was at least $-1.0$ in five of nine task-runs and the regret at most 3.0 in eight of nine, with the single regret above 3.0 at 3.16 (DROP, run 1). Mean regret over the nine task-runs was 1.27 and the median 1.18. For H2, the choices captured 0.45 of the summed possible gain (90\% interval $-0.15$ to $0.97$) against the threshold of 0.5. For H3, the within-task difference averaged over the qualifying tasks was $-0.06$ against the threshold of $+0.10$. Only DROP and CaseHOLD qualified; on FinQA only 70 re-splits had a margin below 1 point. The calibration leader was the held-out best in 0\% of DROP re-splits with margins above 2 points against 13\% below 1 point, and in 26\% against 26\% on CaseHOLD.

\paragraph{Registered comparison with simpler rules.} The registration planned two comparisons on the same calibration questions: R1, and plain highest utility, which is our rule without the tie band. Both had lower mean regret than our rule at $c=2$. Mean regret over the nine task-runs was 0.71 for R1 (90\% interval 0.17 to 1.25) and 0.81 for plain highest utility, against 1.27 for our rule; the medians were 0, 0, and 1.18, and the largest regret was 3.16 for all three. The intervals for the differences from our rule include zero: 0.56 points in favor of R1 ($-0.45$ to $1.58$) and 0.45 in favor of plain highest utility ($-0.21$ to $1.14$). The gap comes almost entirely from CaseHOLD, where R1 chose Sonnet, the best candidate, in all three runs and plain highest utility chose it in two (Table~\ref{tab:ranges}). In this group the registered rule therefore did not improve on a 3-point accuracy margin at $c=2$. In an exploratory comparison at other exchange rates, it had lower mean regret than R1, which ignores $c$: by 1.10 points at $c=0.5$ (0.60 to 1.61), 0.47 at $c=1$ (0.20 to 0.75), and 3.26 at $c=5$ (2.15 to 4.37). The tie band did not help at these rates either: at $c=1$ plain highest utility had mean regret 0.00 against 0.43 for our rule (difference 0.43, 0.15 to 0.72), and at $c=0.5$ and $c=5$ the two did not differ clearly.

\paragraph{When a model was better value, the rule found it.} On FinQA the same model, Qwen3.8 Flash, was chosen in all three runs with margins of 2.4 to 4.9 utility points, and it was the best candidate on test each time, ahead of the best default by 5.5 to 7.6 points. Qwen3.8 Flash was about one accuracy point below Sonnet (77.9\% against 78.9\%, mean over runs) at one eighth of its cost per question (\$0.00054 against \$0.00418). Figure~\ref{fig:finqa} shows all nine candidates on this task.

\begin{fixedfigure}
\centering
\includegraphics[width=0.65\textwidth]{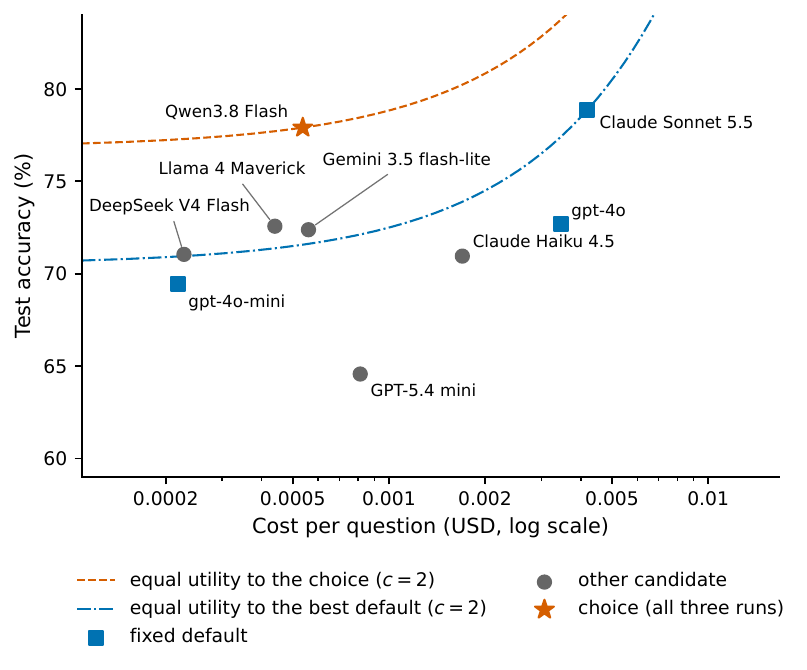}
\caption{FinQA: test accuracy against cost per question (log scale). Each point is one of the nine candidates, mean of three runs on 350 test questions. Star: the choice, Qwen3.8 Flash; squares: the three fixed defaults. Lines mark equal utility at exchange rate $c=2$ to the choice (dashed) and to Sonnet, the best default (dash-dotted).}\label{fig:finqa}
\end{fixedfigure}

\paragraph{When candidates were tied, the choice lost a little.} On DROP and CaseHOLD the choice was within about 3 utility points of the best candidate on test, and every choice was made with a calibration margin below 1 point. On DROP, flash-lite (88.3\% accuracy, \$0.00034 per question) and Sonnet (91.1\%, \$0.00202) had almost equal utility, and the chosen Llama 4 Maverick was 0.1 to 2.4 points below the best default. On CaseHOLD, Sonnet's higher accuracy (85.7\% against 77.3\% for flash-lite) outweighed its cost penalty, so Sonnet, a default, was the best candidate in all three runs and no rule could gain over the defaults. The output limit affected this comparison: Qwen3.8 Flash reached it on 95 of its 1{,}050 CaseHOLD test calls, which were scored as wrong. In an exploratory check on the remaining questions, its utility was above Sonnet's in all three runs (82.0 to 83.9 against 80.6 to 81.4). These questions were selected by Qwen3.8 Flash finishing its answer and may be easier for it, so the check does not show that it would have been the best candidate with a higher limit. The tie band contributed to the CaseHOLD losses: in runs 1 and 2 plain highest utility chose Sonnet, while the rule took the cheaper flash-lite within the 1-point band, at a cost of 1.9 and 2.2 points. On DROP and FinQA the tie band did not change the choice.

\paragraph{Re-split bias in H3.} H3 compares the calibration leader with the best model on the held-out part of the same 550 questions. When two candidates are nearly tied over the whole pool, a candidate that scores well on a random 200-question calibration set scores correspondingly worse on the 350 remaining questions, so the calibration leader is less likely to be the held-out best whenever its lead is large. On DROP, where the three leading candidates were within 1.5 utility points over the whole pool, the leader was never the held-out best in the 175 re-splits with a margin above 2 points. The test therefore cannot separate reliable from unreliable leads on tasks where the candidates tie, which were the only tasks that qualified.

\paragraph{Exploratory summaries.} The following were computed after the registered analysis. Averaged over the nine task-runs, the choice was 1.03 points above the best default (90\% interval $-0.29$ to $+2.35$, from a bootstrap of test questions within each task) and its mean regret was 1.27 (interval $0.08$ to $2.49$). Without the tie band, the mean gain was 1.48 (interval $+0.50$ to $+2.48$). The choice was the same model in all three runs of every task. At $c=5$ the choice beat the best default in eight of nine task-runs, by 3.36 to 4.05 points on DROP (runs 2 and 3), 6.38 to 7.58 on FinQA, and 5.59 to 10.06 on CaseHOLD. At $c=0.5$ and $c=1$ it chose Sonnet, a default, in 11 of the 12 DROP and CaseHOLD combinations of task-run and exchange rate; in the other, DROP run 2 at $c=1$, it chose Llama 4 Maverick, 3.90 points below the best default.

\paragraph{All three groups.} Figure~\ref{fig:gain} places the 23 task-runs of the three groups on one chart. In the six task-runs where the best candidate beat the best default by more than 3 points (BBH, MMLU-Pro, MedQA, and the three FinQA runs), the choice was that best candidate. Every choice that fell below the best default came from a task-run in which no candidate was more than 2.24 points above it.

\begin{fixedfigure}
\centering
\includegraphics[width=0.7\textwidth]{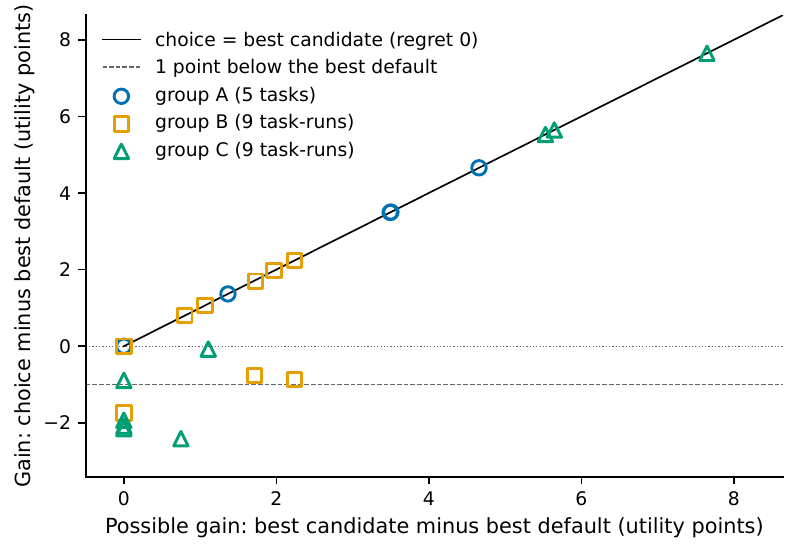}
\caption{Gain against possible gain, all 23 task-runs at exchange rate $c=2$. Gain: test utility of the choice minus the best default; possible gain: best candidate minus the best default. A point on the diagonal is a choice that was the best candidate; its distance below the diagonal is the regret. Dashed line: 1 point below the best default (criterion C1). Several points coincide at zero.}\label{fig:gain}
\end{fixedfigure}

\FloatBarrier
\subsection{When can the winner be trusted?}\label{sec:trust}
This analysis is exploratory. The calibration margin is the lead of the top model on the calibration questions. The 1-point and 2-point thresholds were set after the results of groups A and B were known, so only group C tests them on later data. Every choice made with a margin above 2 points was the best candidate on test (five task-runs in group B, three in group C), and both group B misses and all six group C choices that were not the best candidate had margins below 1 point. All three group C choices above 2 points were on one task, FinQA. In two of the six group C misses (CaseHOLD, runs 1 and 2) the calibration leader was the best candidate and the tie band replaced it. In random re-splits of the group C data (Table~\ref{tab:trust}), the held-out regret of the rule fell from about 1.9 utility points at margins below 1 to 0.6 at margins of 2 to 4 and 0.1 above 4. Part of this fall is an effect of the tie band, which acts only below 1 point: without it, regret was flat at about 1.3 for all margins below 2 points. In group B, choices with margins above 2 points were the best candidate on the whole pool in 88\% of re-splits (mean regret 0.48), against 45\% below 1 point (regret 1.30). In group C re-splits, a non-default choice beat the best default on the held-out questions in 61\% of splits when it led the best default by at least 1 point on calibration, and in 24\% when it led by less. Figure~\ref{fig:trust} compares groups B and C over the same three margin ranges. In both groups mean held-out regret was highest below 1 point (1.30 in group B, 1.92 in group C, or 1.32 in group C without the tie band) and lowest above 2 points (0.48 and 0.38).

\paragraph{What the margin does not show.} In group C the low regret at large margins comes from one task. FinQA supplied 2{,}753 of the 3{,}621 re-splits with margins of 2 points or more, with zero regret. On the other two tasks, without the tie band, regret at margins above 2 points was not clearly lower than below 1 point: 1.73 against 1.08 on DROP and 1.53 against 1.69 on CaseHOLD. Re-splits of a fixed pool are biased against the margin when candidates tie (Section~\ref{sec:groupC}), so these figures do not show that the margin is uninformative within a task, but they give no evidence that it is informative there. In group B, held-out regret was lower above 2 points than below 1 point on CommonsenseQA (0.58 against 2.39) and MATH (0.30 against 1.01), but not on ARC (0.99 against 0.93). The margin indicates whether a task has a clear winner; it does not show that a given choice on a near-tied task is right.

\begin{table}[!htbp]
\centering
\caption{Group C, held-out regret of the rule's choice by calibration margin, over 1{,}000 random 200/350 re-splits of each of the nine task-runs (9{,}000 splits). Last column: mean regret of plain highest utility, without the tie band.}\label{tab:trust}
\begin{tabular}{lrcccc}
\toprule
Margin (points) & Splits & Mean regret & Median & 90th percentile & Mean, no tie band \\
\midrule
below 0.5 & 2{,}035 & 1.90 & 1.91 & 3.84 & 1.33 \\
0.5 to 1 & 1{,}567 & 1.95 & 1.73 & 4.18 & 1.30 \\
1 to 2 & 1{,}777 & 1.32 & 0.99 & 3.17 & 1.32 \\
2 to 4 & 2{,}047 & 0.60 & 0.00 & 2.40 & 0.60 \\
4 or more & 1{,}574 & 0.08 & 0.00 & 0.00 & 0.08 \\
\bottomrule
\end{tabular}
\end{table}

\begin{fixedfigure}
\centering
\includegraphics[width=0.7\textwidth]{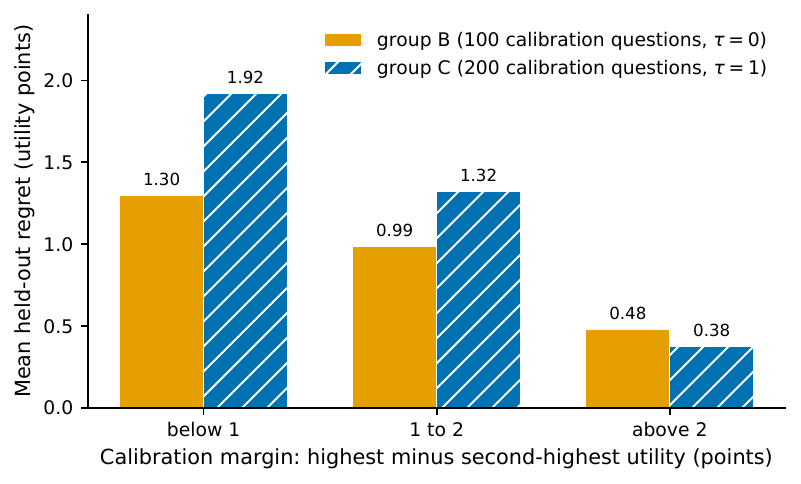}
\caption{Mean held-out regret by calibration margin, groups B and C, at exchange rate $c=2$. Each task-run was split at random 1{,}000 times into calibration and held-out questions. Margin: highest minus second-highest calibration utility; $\tau$: tie band. Without the tie band the first group C bar would be 1.32 instead of 1.92. Splits per bar, from left: group B 3{,}930, 2{,}210, 2{,}860; group C 3{,}602, 1{,}777, 3{,}621.}\label{fig:trust}
\end{fixedfigure}

\FloatBarrier
\subsection{Agreement label}\label{sec:flag}
Table~\ref{tab:flag} reports the label with mini as the second model and Haiku as the answering model on the TAT-QA, BBH, and MMLU-Pro test sets. Accuracy on the confirmed subset exceeded Haiku's overall accuracy by 9.4, 5.2, and 9.6 points, at coverage of 65\%, 81\%, and 67\%. In the end-to-end run, where the answering model was the frozen choice, the lift fell to 3.6 points on MedQA (96.8\% against 93.1\% overall, coverage 79\%) and 0.9 points on TruthfulQA (99.2\% against 98.3\%, coverage 69\%), missing the pre-specified 5.0-point threshold in both. The lift is bounded by the answering model's error rate, which was already low in those two tasks, so the label is most useful where headroom exists. Flagged answers were less accurate in all cases (for example, 79.2\% on MedQA flagged answers). We present the label as a confidence annotation and not as a routing or cost-saving mechanism.

\begin{table}[!htbp]
\centering
\caption{Agreement label (mini agrees with Haiku), test sets of 350 questions. Lift is accuracy on confirmed answers minus Haiku's overall accuracy, in points, with 90\% bootstrap intervals. Coverage: share of questions on which mini and Haiku agree; accuracies are proportions.}\label{tab:flag}
\begin{tabular}{lcccc}
\toprule
Task & Coverage & Confirmed acc. & Haiku overall & Lift [90\% interval] \\
\midrule
TAT-QA & 65\% & 0.828 & 0.734 & $+9.4$ [$+6.2, +12.6$] \\
BBH & 81\% & 0.926 & 0.874 & $+5.2$ [$+3.2, +7.4$] \\
MMLU-Pro & 67\% & 0.902 & 0.806 & $+9.6$ [$+6.8, +12.6$] \\
\bottomrule
\end{tabular}
\end{table}

\FloatBarrier
\subsection{Sensitivity to $c$ and to prices}\label{sec:sens}
The choice depends strongly on $c$. Using the full saved pools (seven pools: GSM8K, TriviaQA, the design MMLU-Pro sample, HotpotQA, TAT-QA, BBH, and the group A MMLU-Pro pool), at $c\ge 2$ the highest-utility model was flash-lite on all seven pools. At $c=1$ it was flash-lite on five, with Sonnet on both MMLU-Pro pools. At $c=0.5$ Sonnet led on GSM8K, both MMLU-Pro pools, and BBH, gpt-4o on TriviaQA, and flash-lite on HotpotQA and TAT-QA. At $c=0.25$ the more expensive models led on six of the seven pools. Scaling flash-lite's price up before the choice changed required roughly 3 to 10 times today's price at $c=2$, depending on the pool. A choice made at today's prices and kept after flash-lite's price rose five-fold lost at most about 1 utility point on any pool, and after a ten-fold rise at most about 4.5 points. These values are offline, exploratory, and use the same pools and candidates as the choices themselves. Price cuts on a stronger, more expensive model can matter sooner: halving Sonnet's price made it the best model on both MMLU-Pro pools, where keeping flash-lite then cost 1.0 and 1.2 points. No single price factor therefore fits every case. We suggest recalibrating when $c$ changes, or when a price change shifts a candidate's cost penalty by about as much as the calibration margin; we did not test this rule of thumb.

\FloatBarrier
\subsection{How many calibration questions are needed}\label{sec:size}
Table~\ref{tab:size} shows how the choice improves with calibration size at $c=2$, averaged over the nine pools. At 100 questions R3 chose the pool's best model in 81\% of draws, with mean held-out regret 0.64 utility points and a 95th-percentile regret of 3.6. Regret fell little beyond 100 questions (0.46 at 150, 0.41 at 200), while the chance of choosing the best model kept rising slowly (86\% and 90\%). The mean hides large differences between pools: at 100 questions R3 chose the best model in 96\% of draws on BBH and 100\% on TruthfulQA but only 54\% on TAT-QA and 52\% on TriviaQA, where candidates are near ties and a wrong choice costs about 1 to 1.5 utility points. R1 did not improve with more questions (60\% to 63\% from 100 to 200 questions at $c=2$, and regret between 1.8 and 2.0), because it ignores $c$ and so is systematically off when $c$ is large: at $c=5$ its mean regret stayed near 5.6 against 0.48 for R3 at 100 questions. At $c=1$ the two rules were closer, and R1 chose the best model slightly more often (73\% against 66\% at 100 questions). On the five group A pools alone, R3 chose the best model in 86\% of draws at 100 questions, with mean regret 0.58, and at equal numbers of evaluations the uniform design again chose the best model most often (86\% against at most 84\% for the adaptive methods).

\begin{table}[!htbp]
\centering
\caption{Calibration size at $c=2$, mean over nine pools (Section~\ref{sec:offline}; 1{,}000 random calibration sets per cell). Regret is measured on the held-out questions: the utility of the best candidate on those questions minus that of the choice.}\label{tab:size}
\begin{tabular}{rcccc}
\toprule
 & \multicolumn{2}{c}{Chooses best model} & \multicolumn{2}{c}{Mean regret} \\
\cmidrule(lr){2-3}\cmidrule(lr){4-5}
Questions & R3 & R1 & R3 & R1 \\
\midrule
10 & 0.46 & 0.44 & 3.42 & 3.64 \\
25 & 0.59 & 0.44 & 2.01 & 3.01 \\
50 & 0.70 & 0.53 & 1.18 & 2.37 \\
100 & 0.81 & 0.61 & 0.64 & 1.85 \\
150 & 0.86 & 0.60 & 0.46 & 2.01 \\
200 & 0.90 & 0.63 & 0.41 & 1.78 \\
\bottomrule
\end{tabular}
\end{table}

\FloatBarrier
\subsection{Adaptive allocation of calibration evaluations}\label{sec:adaptive}
At equal numbers of model evaluations, neither successive halving nor UCB-E chose the best model more often than the uniform design with shared questions (Table~\ref{tab:adaptive}). At $m=100$ (500 evaluations) the uniform design chose the best model in 81\% of repetitions with mean regret 0.40; the best adaptive variants reached 77\% with regret 0.56 to 0.58. UCB-E with $a=0.1$ did worse (63\% with regret 1.38) and is not shown in the table. The adaptive methods spent less money when they stopped answering with expensive candidates early: paired successive halving spent \$0.43 per calibration against \$0.81 for the uniform design. Sharing questions across candidates mattered: successive halving with a separate stream per candidate chose the best model in 67\% of repetitions and had regret 1.12. At an equal number of evaluations, their advantage is therefore lower spend, not a better choice. At similar spend, paired successive halving did better: it chose the best model in 77\% of repetitions for \$0.43, against 70\% for \$0.40 with the uniform design. With only five candidates the room for adaptive methods to help is small, and we did not test them at exactly equal dollar spend or with the more recent cost-aware variants.

\begin{table}[!htbp]
\centering
\caption{Adaptive allocation versus the uniform design at $c=2$, mean over nine pools (Section~\ref{sec:offline}), 500 repetitions. Best: share of repetitions that chose the pool's best model. Budget is $5m$ model evaluations. Regret is the whole-pool utility of the pool's best model minus that of the choice, so it is lower than the held-out regret in Table~\ref{tab:size}. Spend is mean estimated list-price cost of the calibration evaluations.}\label{tab:adaptive}
\small
\begin{tabular}{lcccccc}
\toprule
 & \multicolumn{3}{c}{$m=50$ (250 evaluations)} & \multicolumn{3}{c}{$m=100$ (500 evaluations)} \\
\cmidrule(lr){2-4}\cmidrule(lr){5-7}
Method & Best & Regret & Spend & Best & Regret & Spend \\
\midrule
Uniform, shared questions & 0.70 & 0.92 & \$0.40 & 0.81 & 0.40 & \$0.81 \\
Successive halving, shared & 0.66 & 1.20 & \$0.21 & 0.77 & 0.58 & \$0.43 \\
Successive halving, separate & 0.55 & 2.03 & \$0.22 & 0.67 & 1.12 & \$0.44 \\
UCB-E, $a=0.5$ & 0.65 & 1.21 & \$0.36 & 0.75 & 0.69 & \$0.64 \\
UCB-E, $a=2$ & 0.66 & 1.21 & \$0.38 & 0.77 & 0.56 & \$0.72 \\
\bottomrule
\end{tabular}
\end{table}

\FloatBarrier
\subsection{Cost per correct answer versus utility}\label{sec:cpc}
Ranking candidates by cost per correct answer, which takes no exchange rate, placed gpt-4o-mini first, flash-lite second, and Sonnet last in all nine pools; Haiku and gpt-4o took the middle ranks. The ranking follows list price because costs per question differ by a factor of about 19 or more across candidates while accuracies differ by a few points. The utility choice at $c=2$ therefore differed from the cost-per-correct choice in all nine pools. The two choices coincided only at much larger exchange rates ($c=20$ on HotpotQA and TAT-QA, and $c=50$ on GSM8K). The comparison is a limited one: the cost-of-pass framework was designed to compare models and human alternatives and to track frontier cost over time, not to select among deployed models, and our ratio is a single-attempt, dataset-level simplification of it. It shows that a ratio with no stated exchange rate cannot express a preference for accuracy over cost, which is the quantity our protocol makes explicit.

\FloatBarrier
\subsection{Cost of calibration}
Calibrating all five candidates on 100 questions cost between about \$0.5 (TruthfulQA) and \$1.0 (MMLU-Pro) per task in estimated list-price cost. We did not compute break-even production volumes.

\section{Practical guidelines}\label{sec:guide}
The results suggest the following guidelines for teams that choose an LLM for an intelligent system. They come from the tasks and candidates tested here and should be checked on the deployer's own data.
\begin{enumerate}
  \item \textbf{State the exchange rate before calibrating.} The choice depends strongly on $c$ (Section~\ref{sec:sens}); on MMLU-Pro the better of two frozen choices reversed between $c=0.5$ and $c=2$ (Table~\ref{tab:mmlu}). Writing $c$ down makes this dependence visible and open to review by the system's owner.
  \item \textbf{Calibrate every candidate on the same questions, 100 to 200 per task type.} In replays on the nine group A and design pools, 100 shared questions chose the best model in 81\% of draws and 200 in 90\% (Table~\ref{tab:size}); with ten closely matched candidates in group B, 200 questions found the best candidate in 79\% of re-splits against 64\% with 100. Sharing questions across candidates mattered more than adaptive allocation (Section~\ref{sec:adaptive}).
  \item \textbf{Read the calibration margin before acting.} In groups B and C, a margin above 2 utility points marked the best candidate in every task-run where it occurred (Section~\ref{sec:trust}), but the registered within-task test of this threshold (H3) was not supported, so it is a starting point and not a guarantee. A margin below 1 point means the calibration questions cannot separate the leaders: any of them may be best on new questions, and choosing among them cost up to about 2.4 points against the defaults in group C. Treat such a result as a tie and decide on other grounds, such as provider reliability or latency, or calibrate on more questions. Breaking ties toward the cheaper model cost about 2 points in two CaseHOLD runs (Table~\ref{tab:groupC}), so no fixed tie rule is recommended.
  \item \textbf{Use adaptive allocation when calibration cost matters.} Successive halving on shared questions cut calibration spend roughly in half at a small loss in choice quality (Table~\ref{tab:adaptive}).
  \item \textbf{Recalibrate when conditions change.} Recalibrate when a price change shifts a candidate's cost penalty by about as much as the calibration margin, when $c$ changes, or when new candidates appear (Section~\ref{sec:sens}).
  \item \textbf{Log cost per call and keep infrastructure failures apart.} Costs billed per call include reasoning tokens that some models produce even when reasoning is requested off, and are more reliable than estimates from list prices. Calls that fail before reaching the provider, for example on name resolution or an account credit limit, say nothing about the model and should be re-sent rather than counted against it.
\end{enumerate}

\section{Limitations}\label{sec:limits}
\paragraph{Evidence.} The tasks are public benchmarks with automatic scoring, mostly multiple choice or numeric, all in English; no agentic task and no deployed workload was tested. Group A used one run per candidate. TAT-QA questions were consecutive, so several can share a document, and the question-level intervals for that task may be too narrow. In group C, which used the strongest design, the three registered hypotheses were not supported, and the positive results for that group are exploratory. Some FinQA reference answers are wrong (for example, an absolute change stored for a question that asks for a percentage change); this lowers every candidate's accuracy but does not favor any one of them. Costs depend on the prices at the time of collection, and model settings differ between groups (Section~\ref{sec:settings}).

\paragraph{Design.} The rule was designed on four pools that are not part of the evaluation. The criteria for groups A and B were fixed in dated files but not in an external registry, and group B was planned after group A's results were known. The tie band and the margin thresholds used in group C were adopted from offline analyses of groups A and B shortly before registration, and the tie band raised mean regret in group C. The H3 test is biased against its hypothesis on tasks where candidates tie (Section~\ref{sec:groupC}), and the best default is chosen in hindsight, which favors the defaults. The exchange rate is an input chosen by the author, and the conclusions for each task change with it.

\section{Conclusion}
A short calibration with an explicit exchange rate, followed by a frozen choice, found the best candidate when one stood out: in all five group A tasks it chose the highest-utility candidate, although on TAT-QA the gain over the best default was not distinguishable from zero and on TruthfulQA the choice was itself a default, and on FinQA it chose the best of nine candidates in all three registered runs, 5.5 to 7.6 utility points above the best of three defaults. When candidates were nearly tied, the choice lost up to about 2.4 points against the best default. None of the three registered hypotheses was supported, and in the registered group an accuracy margin and plain highest utility had lower mean regret at $c=2$ than our rule with its tie band, by amounts within the uncertainty of the study. The calibration margin separated tasks with a clear winner from tasks without one, but was not a reliable guide when candidates were nearly tied. The study supports a practical claim: stating $c$, calibrating all candidates on shared questions, and reading the margin is a low-cost way to choose among a few models. It does not show that the procedure beats per-query routing, and it was not evaluated on agentic tasks.

\section*{Data availability}
The group C registration is available at a view-only link (\url{https://osf.io/eacy7/overview?view_only=681faeecec4743a5b29e48b23f670ee6}). The question sets, per-question results, and analysis code are available at a repository (\url{https://anonymous.4open.science/r/cost-aware-llm-selection-233C/}) and will be released in a public repository with a DOI upon journal publication.

\section*{Declaration of competing interest}
The author is employed by IBM. IBM did not fund this research, and no IBM products were evaluated in the study. The author declares no other competing interests.

\section*{Acknowledgments}
The author is grateful to Bharanidharan Shanmugam (Charles Darwin University) for his support and guidance throughout this work.

\section*{Funding}
This research received no external funding.

\section*{Declaration of generative AI and AI-assisted technologies in the manuscript preparation process}
Generative AI tools (Claude, Anthropic; Microsoft Copilot) were used to assist with language editing, review of the manuscript and verification of analysis code and reported numbers. The author reviewed and verified all content and takes full responsibility for it.

\appendix
\section{Registered comparisons for group C and exchange-rate ranges}\label{app:registered}
Table~\ref{tab:ranges} gives, for every task-run, the range of exchange rates over which the rule makes the same choice on the calibration questions, and the test regret of the two simpler rules. Table~\ref{tab:noanswer} gives the failed calls and unreadable answers in group C.

\begin{table}[!htbp]
\centering
\caption{Choices at $c=2$ and test regret (utility points) for all 23 task-runs. $c$ range: exchange rates over which the rule makes the same choice on the calibration questions; in group C it includes the tie band. Plain: highest calibration utility without a tie band, which is the rule itself in groups A and B.}\label{tab:ranges}
\footnotesize\setlength{\tabcolsep}{4pt}
\begin{adjustbox}{max width=\linewidth}
\begin{tabular}{lrllrlrlr}
\toprule
Task & Run & $c$ range & Choice & Regret & R1 choice & Regret & Plain choice & Regret \\
\midrule
TAT-QA & 1 & 0.00 to 42.0 & flash-lite & 0.00 & flash-lite & 0.00 & flash-lite & 0.00 \\
BBH & 1 & 0.36 to 181.3 & flash-lite & 0.00 & flash-lite & 0.00 & flash-lite & 0.00 \\
MMLU-Pro & 1 & 1.66 to 111.6 & flash-lite & 0.00 & Sonnet & 4.66 & flash-lite & 0.00 \\
MedQA & 1 & 1.08 to 94.3 & flash-lite & 0.00 & Sonnet & 6.71 & flash-lite & 0.00 \\
TruthfulQA & 1 & 0.00 to 5.66 & Sonnet & 0.00 & Sonnet & 0.00 & Sonnet & 0.00 \\
\addlinespace
ARC & 1 & 0.00 to 3.81 & GPT-5.4 mini & 3.11 & DeepSeek V4 Flash & 2.51 & GPT-5.4 mini & 3.11 \\
ARC & 2 & 1.25 or more & DeepSeek V4 Flash & 2.47 & DeepSeek V4 Flash & 2.47 & DeepSeek V4 Flash & 2.47 \\
ARC & 3 & 0.74 to 5.19 & flash-lite & 0.03 & DeepSeek V4 Flash & 1.65 & flash-lite & 0.03 \\
CommonsenseQA & 1 & 0.00 to 170.5 & Qwen3.8 Flash & 0.00 & Qwen3.8 Flash & 0.00 & Qwen3.8 Flash & 0.00 \\
CommonsenseQA & 2 & 0.00 to 178.2 & Qwen3.8 Flash & 0.00 & Qwen3.8 Flash & 0.00 & Qwen3.8 Flash & 0.00 \\
CommonsenseQA & 3 & 0.00 to 186.9 & Qwen3.8 Flash & 0.00 & Qwen3.8 Flash & 0.00 & Qwen3.8 Flash & 0.00 \\
MATH (integer) & 1 & 1.14 or more & DeepSeek V4 Flash & 0.00 & DeepSeek V4 Flash & 0.00 & DeepSeek V4 Flash & 0.00 \\
MATH (integer) & 2 & 1.93 or more & DeepSeek V4 Flash & 1.75 & Sonnet & 0.00 & DeepSeek V4 Flash & 1.75 \\
MATH (integer) & 3 & 0.00 to 3.55 & Sonnet & 0.00 & Sonnet & 0.00 & Sonnet & 0.00 \\
\addlinespace
DROP & 1 & 1.13 to 48.5 & Llama 4 Maverick & 3.16 & Llama 4 Maverick & 3.16 & Llama 4 Maverick & 3.16 \\
DROP & 2 & 0.57 to 21.2 & Llama 4 Maverick & 2.08 & Llama 4 Maverick & 2.08 & Llama 4 Maverick & 2.08 \\
DROP & 3 & 1.41 to 6.31 & Llama 4 Maverick & 1.18 & Sonnet & 1.11 & Llama 4 Maverick & 1.18 \\
FinQA & 1 & 0.28 to 16.9 & Qwen3.8 Flash & 0.00 & Qwen3.8 Flash & 0.00 & Qwen3.8 Flash & 0.00 \\
FinQA & 2 & 0.00 to 19.4 & Qwen3.8 Flash & 0.00 & Qwen3.8 Flash & 0.00 & Qwen3.8 Flash & 0.00 \\
FinQA & 3 & 0.00 to 17.7 & Qwen3.8 Flash & 0.00 & Qwen3.8 Flash & 0.00 & Qwen3.8 Flash & 0.00 \\
CaseHOLD & 1 & 1.82 to 2.38 & flash-lite & 1.93 & Sonnet & 0.00 & Sonnet & 0.00 \\
CaseHOLD & 2 & 1.81 to 4.43 & flash-lite & 2.15 & Sonnet & 0.00 & Sonnet & 0.00 \\
CaseHOLD & 3 & 1.52 to 4.18 & flash-lite & 0.89 & Sonnet & 0.00 & flash-lite & 0.89 \\
\bottomrule
\end{tabular}
\end{adjustbox}
\end{table}

\begin{table}[!htbp]
\centering
\caption{Group C calls per model over all tasks and runs. Failed: no response after re-sending. No answer: a response with no extractable answer, scored as wrong. Mistral Large has fewer calls because it was left out of DROP and FinQA.}\label{tab:noanswer}
\begin{tabular}{lrrr}
\toprule
Model & Calls & Failed & No answer \\
\midrule
gpt-4o-mini & 4{,}950 & 0 & 2 \\
gpt-4o & 4{,}950 & 0 & 11 \\
Haiku & 4{,}950 & 0 & 54 \\
Sonnet & 4{,}950 & 0 & 0 \\
flash-lite & 4{,}950 & 0 & 45 \\
DeepSeek V4 Flash & 4{,}950 & 0 & 89 \\
Qwen3.8 Flash & 4{,}950 & 0 & 240 \\
Llama 4 Maverick & 4{,}950 & 0 & 17 \\
Mistral Large & 3{,}150 & 28 & 3 \\
GPT-5.4 mini & 4{,}950 & 0 & 44 \\
\bottomrule
\end{tabular}
\end{table}

\section{Deviations from the group C registration}\label{app:deviations}
Two deviations occurred during group C collection. Neither changed the registered rules, the question sets, or the registered collection and analysis code, whose hashes match the registration. The order of collection and the timing of re-sends were set by a separate script that calls the registered code. It was written after registration and is not among the hashed files. The repairs changed this script and added a recovery script. The registration required at least three re-sends but did not set their spacing.

\emph{Run 1 collected again.} During the first collection of run 1, the API key reached a credit limit of its own, separate from the account balance, and the aggregator refused 3{,}335 calls; in addition, calls that failed on network errors or rate limits were re-sent three times within seconds and then recorded as failed. These failures left candidates out of tasks under the 95\% rule for reasons unrelated to the models. The files of that collection were archived unchanged, the limit was raised, re-sends were spaced by 1, 5, and 15 minutes, and run 1 was collected again on the same questions.

\emph{Calls that never reached the provider.} In the repeated collection, 532 calls failed because the collecting computer could not resolve the aggregator's host name, so the requests were never sent and were not billed. They had been recorded as final after three re-sends, which left candidates out of tasks. These calls were re-sent, the stages skipped because of them were collected, and the nine choices were recomputed by the registered code from calibration answers only; the earlier choice files were archived unchanged. Because every candidate answers every test question whatever the choice, recomputing a choice does not change the data collected. The remaining 28 final failures were rate-limit errors from Mistral Large's provider and were kept, which left Mistral Large out of DROP and FinQA.

\emph{Effect on the choices.} Both repairs were decided from the collection log, which lists the choices and the failed calls, before any test results were examined. After each repair, the registered selection procedure was applied using calibration data only. The selected model changed from Llama 4 Maverick to Qwen3.8 Flash in all three FinQA runs, and it also changed in DROP run 1 and CaseHOLD run 3. The disrupted run 1 files and all earlier choices are in the data package.

\printcredits

\bibliographystyle{cas-model2-names}
\bibliography{refs}

\end{document}